\documentclass{zlab}

\usepackage[T1]{fontenc}
\usepackage{tgpagella}
\usepackage{mathpazo}
\usepackage{inconsolata}

\usepackage{xspace}
\usepackage{graphicx,amsmath,amssymb,hyperref}
\usepackage{etoc}
\usepackage[authoryear,round]{natbib}
\usepackage{xcolor}
\usepackage{multirow}
\usepackage{makecell}
\usepackage{float}
\usepackage{wrapfig}
\usepackage{placeins}
\usepackage{caption}
\usepackage{subcaption}
\usepackage{booktabs}
\usepackage{nicefrac}
\usepackage{tablefootnote}
\usepackage{listings}
\graphicspath{{images/}}

\definecolor{darkblue}{rgb}{0, 0, 0.5}
\definecolor{titleblue}{HTML}{2F5496}
\hypersetup{
  colorlinks=true,
  urlcolor=darkblue,
  linkcolor=darkblue,
  citecolor=darkblue,
  filecolor=black,
  pdfborder={0 0 0}
}
\AtBeginDocument{}

\newcommand{\nhpgithuburl}{https://github.com/liujonathan24/NetHack-hub}
\newcommand{\github}{\raisebox{-1.3pt}{\includegraphics[height=1.05em]{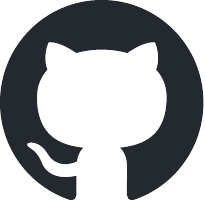}}\xspace}

\makeatletter
\fancypagestyle{firststyle}{
  \fancyhead[L]{}
  \fancyhead[C]{}
  \fancyhead[R]{}
  \fancyfoot[L]{\footnotesize \the\correspondingauthor}
  \fancyfoot[C]{}
  \fancyfoot[R]{}
}
\renewcommand\paragraph{\@startsection{paragraph}{4}{\z@}{1.25mm \@plus 0.5ex \@minus 0.2ex}{-0.5em}{\normalfont\normalsize\bfseries}}
\makeatother

\DeclareTextFontCommand{\textbf}{\bfseries}
\newcommand{\balmin}{\ensuremath{\mathrm{BAL}_{\min}}\xspace}   
\newcommand{\balmax}{\ensuremath{\mathrm{BAL}_{\max}}\xspace}   
\newcommand{\Pae}{Prime-agent-explore\xspace}                    
\newcommand{\PAE}{Prime-Agent-Explore\xspace}                    
\newcommand{\netcore}{NetCore\xspace}                            
\newcommand{\baseharness}{Prime Agent $+$ \netcore}             
\newcommand{\nhp}{NetHack+\xspace} 

\title{\centering \fontsize{18}{24}\selectfont{\textcolor{titleblue}{NetHack+}: A Configurable Environment for Long-Horizon Agent Research}}

\author{
    \vspace{-.15cm}
    \parbox{\textwidth}{\centering
        Jonathan Liu$^{1,2,*}$ \quad
        Alex L. Zhang$^{2,3}$ \quad
        Seth Karten$^{1,2}$
    }
    \\
    \vspace{.3cm}
    {\normalfont\fontsize{11}{15}\selectfont $^{1}$Princeton University \quad $^{2}$Prime Intellect \quad $^{3}$MIT}
}
\correspondingauthor{$^{*}$Work done as part of the Prime Intellect Residency. \quad Correspondence: \texttt{jonathanliu@princeton.edu}}

\makeatletter
\renewcommand{\abscontent}{}%
\makeatother

\newenvironment{abstractblock}{%
  {\centering\large\bfseries Abstract\par}
  \vspace{0.2em}
  \begin{list}{}{%
      \setlength{\leftmargin}{2em}
      \setlength{\rightmargin}{2em}
      \setlength{\topsep}{0pt}
      \setlength{\parsep}{0pt}
  }
  \item[]
}{%
  \end{list}
  \par\normalfont\vspace{1em}
}

\newcommand{\abstractcontent}{%
\looseness=-1
NetHack remains a challenging benchmark for long-horizon decision-making despite extensive research employing reinforcement learning, imitation learning, and language-model agents. A substantial difficulty in NetHack derives from the lack of infrastructure surrounding the game. As a result, we present \nhp, an upgraded game engine with 17 settings for varying game difficulty, $2.1\times$ the throughput of the NetHack Learning Environment (NLE) at $64$ games per thread, and integrations into Gym and Prime Intellect's Verifiers. We accomplish this by refactoring NLE to allow saving and restoring game state, configurable game mechanics, and custom observation and action interfaces embedded in modern LLM harnesses (Prime Agent and Claude Code). We also package a new metric \balmin to reward balanced progression in dungeon depth and experience, motivated by successful human runs and designed to limit rewards for agents that descend without gaining experience. Experimentally, interface improvements and continual harness optimization yield modest gains in \balmin, reaching approximately $1.5\times$ baseline performance. To demonstrate the utility of checkpointing, we introduce \Pae, an orchestrator-based search algorithm that selects saved checkpoints and guides subsequent exploration. Using $30$ attempts with full vision, \Pae reaches $11.4$\% \balmin and $34.7$\% \balmax, improving over the single-life baseline by $8.6\times$ and $3.5\times$, respectively, and exceeding the best of $k$ independent lives with the same number of attempts by $1.6$--$2.8\times$. With fog-of-war, \Pae reaches $6.0$\% \balmin and $30.9$\% \balmax, against $4.0$\% and $13.2$\% for the strongest single-life entry on the BALROG leaderboard (GPT-6 Astra). We also evaluate \Pae on MiniHack, Crafter, and TextWorld, where it improves over a single attempt on all three and reaches the highest reported score on TextWorld.
}

\begin{document}

\begingroup
\makeatletter
\let\raggedright\centering
\makeatother
\vspace*{-0.9cm}
\maketitle
\endgroup

\setlength{\skip\footins}{1cm}

\vspace{-0.72cm}
{\centering\small
    \github \href{\nhpgithuburl}{\textbf{Code}}
\par}

\vspace{-0.28cm}

\begin{figure}[!ht]
    \centering
    \includegraphics[width=\textwidth]{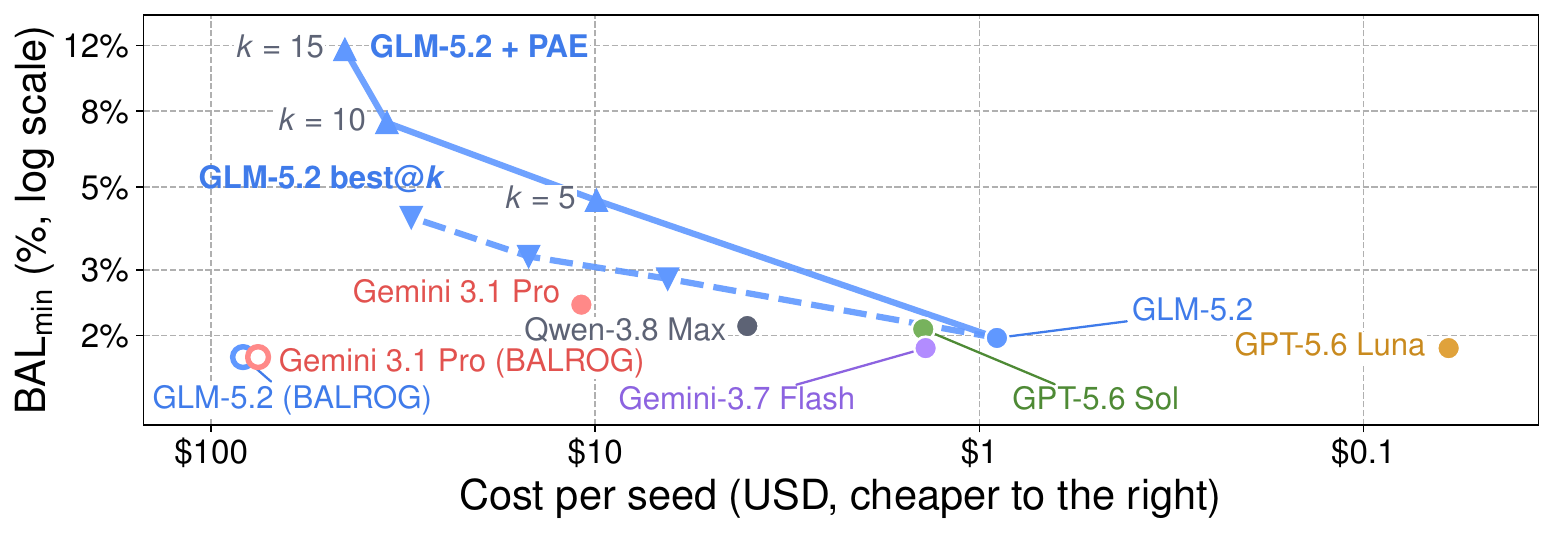}
    \caption{\textbf{\balmin Progress in NetHack vs.\ Cost per Game.} Each dot represents the median \balmin and the mean cost per game, in BALROG's harness (hollow) or ours (filled). The lines start from GLM-5.2's single life in our harness and add $k=5$, $10$ and $15$ attempts per seed, with the Prime-Agent-Explore (PAE) algorithm (solid) or best@$k$ (dashed).}
    \label{fig:teaser}
\end{figure}

\vspace{-0.05cm}

\begin{abstractblock}
\abstractcontent
\end{abstractblock}

\newpage

\section{Introduction}

\label{sec:intro}


For decades, games have served as benchmarks for machine learning, driving new architectures and better learning algorithms \citep{tesauro1994td, campbell2002deep, mnih2013playing, silver2016mastering, karten2025pok, foundation2026arc}. With rich, synthetic environments, games offer the ability to test agents on complex tasks while maintaining full visibility over the environment. Each game requires its own profile of skills, making games strong targets for measuring generalization of diverse abilities, including perception, planning, and control.


Substantial research has focused on applying language models to play games~\citep{hu2025lmgamebenchgoodllmsplaying, zhang2026videogamebenchvisionlanguagemodelscomplete}, with rapid progress being made over the past year. Language models now reach human-level performance on Pok\'emon battles \citep{karten2025pok,karten2026pokeagent}, Baba Is You \citep{cloos2024baba}, and other games in BALROG \citep{paglieri2025balrog}. However, no benchmark agent comes close to solving NetHack \citep{kuttler2020nethack} with no human help.\footnote{Although GPT-6 Astra ascended one supervised game in September 2026 with an agent-built harness \citep{kenny2026llmbeatnethack}.} At the NeurIPS 2021 NetHack Challenge \citep{hambro2022insights}, none of the agents came close to completing the game, and the winning entry was symbolic. LLM-agent methods \citep{jeurissen2024playing, paglieri2025balrog} have matched deep-RL models but remain weaker in benchmark play than the neuro-symbolic bot AutoAscend \citep{sypetkowski2021autoascend}.


Immediately, NetHack contains the intersection of many of the hardest classical reinforcement learning (RL) challenges, including limited visibility with overloaded glyphs, stochasticity in both game transitions and level generation, long-horizon navigation across procedurally generated floors, and a high-dimensional action space. 

Beyond the game mechanics, poor infrastructure plays a large role in NetHack's difficulty. NetHack's user interface requires \texttt{vi}-style movement keys, and toggle-based menus waste token context and hide attributes of the NetHack environment that were never designed to be exposed programmatically \citep{matthews2026revisitingthenethack}. Furthermore, the NetHack Learning Environment (NLE) \citep{kuttler2020nethack} can only play one game per process since the game state consists of hundreds of global variables scattered across the code base. This prevents NLE from supporting checkpoints and state restoration and checkpoint-based search algorithms that use them. 

Finally, evaluating progress is difficult when agents rarely win. The sparse reward has motivated research into intermediate progression metrics, including learned intrinsic rewards and weighted combinations of exploration, health, and other game statistics \citep{klissarov2024motif,henaff2025scalable,matthews2026hierarchical}. For language model evaluations, BALROG \citep{paglieri2025balrog} is the prevalent progression metric. This metric, which we denote \balmax, scores a trace by the higher of two human-derived ascension-probability scores, given a dungeon depth and experience level. However, this maximum allows agents to improve their score by descending without gaining experience. Our evaluations show that agents descend rapidly but die early (\autoref{fig:progression_pair}), motivating a metric that rewards progress in both dimensions.


To modernize the infrastructure, we introduce \nhp, a more flexible port of the NetHack game engine. Integrated into \texttt{PufferLib} \citep{suarez2024pufferlib, sanders2026beatingautoascend} and Prime Intellect \texttt{verifiers} \citep{primeintellect2026verifiersv1}, \nhp provides thousands of games per process ($2.1\times$ NLE's throughput at $64$ games per thread and over $20\times$ the checkpoint/restore speed of NLE), live-editing of gameplay constants (e.g., toggling off fog-of-war, adjusting health), and constant-time checkpointing. Within \nhp, we integrate common LLM harnesses, such as Prime Agent and Claude Code, and use a default set of skills instead of single actions. Together, these refactors let us ablate the effect of perception and control inefficiencies on a model's planning capability. In one example, we test the hypothesis that locked doors waste agent actions by unlocking standard doors (\autoref{sec:harness_ablation}). We also run baseline Continual Harness experiments, in which an orchestrator edits the agent's memories and skills between games (\autoref{sec:continual}) \citep{karten2026continual}.

We propose \balmin as the lower of the two human-derived Dlvl and XL scores. This design is motivated by the consistent progression in both depth and experience observed in successful human runs (\autoref{fig:progression_ge}). Four of the five interventions that increase \balmin decrease \balmax, illustrating how the choice of metric changes the assessment of agent progress (\autoref{tab:interventions}).


To demonstrate the utility of checkpointing functions, we introduce \PAE (PAE), a checkpointed search algorithm for LLM agents in NetHack, significantly improving their performance (\balmin rises from $1.32$\% to $11.38$\%, a $762$\% increase). Furthermore, we test generalization to MiniHack, TextWorld, and Crafter, finding similar improvements (\autoref{sec:go-explore}). We summarize our contributions below:


\begin{enumerate} 

\item \textbf{\nhp:} An updated package for evaluating agents in NetHack with modern agent harness integrations that increases \balmin by $25\%$ while decreasing costs by $94\%$ and a more customizable game engine than NLE (17 settings) that holds thousands of games per process ($2.1\times$ NLE's throughput at $64$ games per thread).

\item \textbf{BAL$_{\textbf{min}}$:} An improved metric that rewards balanced progression in dungeon depth and experience and punishes empirical reward hacking behavior of LLM agents.

\item \textbf{\PAE:} A checkpointed exploration algorithm based on Go-Explore that achieves $11.38$\% \balmin with full vision and $6.03$\% \balmin with fog-of-war, $1.5\times$ the strongest single-life entry on the BALROG leaderboard ($4.03$\%, GPT-6 Astra) \citep{paglieri2025balrog}. PAE additionally beats the best of $k$ independent games by $1.6$--$2.8\times$ at the same number of attempts.

\end{enumerate}

\section{Background Work}\label{sec:background}


\paragraph{NetHack.}NetHack, from 1987, is one of the oldest roguelike games. In the terminal game, a player descends to the lowest floor of a procedurally generated dungeon to retrieve the Amulet of Yendor and return to the surface without dying, battling hundreds of monsters and navigating environmental traps along the way. NetHack is challenging for humans and across the $46.8$k human games from the NetHack Learning Dataset (NLD) \citep{hambro2022dungeons}, only $1.8\%$ end in an ascension. 

Popularized through the Gym environment NLE \citep{kuttler2020nethack} and the NeurIPS NetHack Challenge \citep{hambro2022insights}, NetHack has been studied with symbolic agents \citep{sypetkowski2021autoascend}, deep reinforcement learning \citep{piterbarg2023nethack, henaff2025scalable, matthews2026hierarchical}, imitation learning \citep{mazoure2023accelerating, tuyls2023scaling}, and language models \citep{klissarov2024motif, jeurissen2024playing, paglieri2025balrog}. 

\paragraph{NetHack Benchmarks.} Despite minimal progress in NetHack since the NetHack Challenge, the infrastructure for the game has not improved, nor have easier, scaffolding variants been introduced. Only one other benchmark, MiniHack \citep{samvelyan2021minihack}, is built on NetHack. MiniHack designs custom NetHack dungeon levels with the same actions and observations, but with different objectives. SkillHack \citep{matthews2022hierarchical} extends MiniHack with procedurally generated environments. However, RL models and LLMs have been able to saturate MiniHack, yet neither method transfers to NetHack \citep{paglieri2025balrog}. MiniHack fixes the data format and varies objectives in an environment. In contrast, in \nhp, we fix the objective of NetHack, but add 17 game settings that can be adjusted to make the game more approachable. 


\paragraph{BALROG's Limitations.}BALROG is a benchmark that measures LLM performance on a suite of games, including NetHack. It finds that models score under $7$\% on NetHack \citep{paglieri2025balrog}. However, models ranked on this leaderboard are evaluated in a fixed harness that limits their performance due to not being up to standard with modern harnesses. The largest two issues are the fixed history of 16 observations and the lack of agent skills that provide action chunking over NetHack vi commands. Research on popular and modern agent harnesses \citep{anthropic2025claudecode, anysphere2025cursorcli, openai2025codex, deepseek2026harness, ronacher2026pi, primeintellect2026primeagent} finds that providing all observations rather than a fixed number better represents the capabilities of frontier models. Furthermore, use of skills has been found to enable cheaper and more performant agents. Recent benchmarks allow models to use specific user-provided harnesses, informing our decision to offer both Prime Agent and Claude Code as configurable harnesses in \nhp.


\paragraph{Search-based Algorithms.}Game-playing agents frequently use search to identify promising sequences of actions. These methods require the ability to save and restore states, an ability that underpins tree search in board games \citep{silver2016mastering, silver2018general, schrittwieser2020mastering}, exploration under sparse rewards \citep{mouret2015illuminating, ecoffet2021first}, reverse curricula methods \citep{florensa2017reverse, resnick2018backplay, salimans2018learning}, and skill libraries that accumulate reusable behaviors \citep{wang2023describe, wang2023voyager, wang2025jarvis}. Following similar work for agents \citep{dong2026deltabox, zhang2026webrollback}, we adopt a framework similar to Go-Explore and its successors, returning to checkpoints before exploring onward \citep{ecoffet2021first, zhang2024omni, lu2025intelligent}.

\section{Methods}

\label{sec:env}

\paragraph{Formalism.}We model NetHack as a partially observable Markov Decision Process (POMDP) \citep{sutton1998reinforcement}. A POMDP is defined as a tuple $\langle S, A, \Omega, P, O, R\rangle,$ denoting the state space $S$, action space $A$, and observation space $\Omega$. At time $t$ with state $s_t$, an agent receives an observation $o_t \in \Omega$ drawn from the observation function $O(\cdot \mid s_t)$ and makes a decision $a_t \in A.$ The environment then transitions to $s_{t+1} \sim P(\cdot \mid s_t, a_t).$ The environment also returns a reward $r_t = R(s_t, a_t)$. We write $h_t = (o_1, \ldots, o_t)$ for the observation history available at time $t$.


\paragraph{\nhp Engine.}\label{Engine}

To support studies of long-horizon planning, we make three modifications to the game. We make features such as partial observability configurable through game flags, we expose difficulty via environment variables, and we programmatically expose game internals, enabling the development of custom observations and skills (as seen in \autoref{sec:background}).

In our refactor of NetHack’s codebase of over 100,000 lines, we gather the mutable state into a single per-environment struct, with the most commonly modified fields placed on its entries to optimize for cache lines. Example user-set knobs that we include are vision toggles, fog-of-war range, health regeneration speed, and map generation. \autoref{tab:engine-main} notes a key set of functionalities, and we provide a full list with a detailed comparison to NLE and MiniHack in \autoref{app:engine}.

\begin{table}[h]
\centering\small
\setlength{\tabcolsep}{5pt}
\begin{tabular}{llll}
\toprule
Capability & NLE & MiniHack & \nhp \\
\midrule
Full NetHack & yes & no (sub-tasks) & yes \\
Environments per process & $1$ & $1$ & thousands \\
Save, restore, branch game state & no & no & yes, $\mathcal{O}(1)$ \\
Edit hero stats and depth at run time & no & task setup only & yes \\
Difficulty knobs (generation / character / live) & $0$ & task-authored & $6$ / $0$ / $11$ \\
Serialize and transplant a level & no & no & yes \\
Observation formats & $1$ & $1$ & $12$ \\
Action surfaces & vi & vi & vi, NetPlay, \netcore, code \\
\bottomrule \\
\end{tabular}
\caption{\textbf{Infrastructure Comparison.} Capabilities of NLE, MiniHack, and \nhp game engines. \autoref{tab:engine-compare} and \autoref{tab:knobs} give the full comparison and knob list.}
\label{tab:engine-main}
\end{table}

\paragraph{Agent Interface.}

\begin{figure}[t!]

\centering

\includegraphics[width=0.8\linewidth]{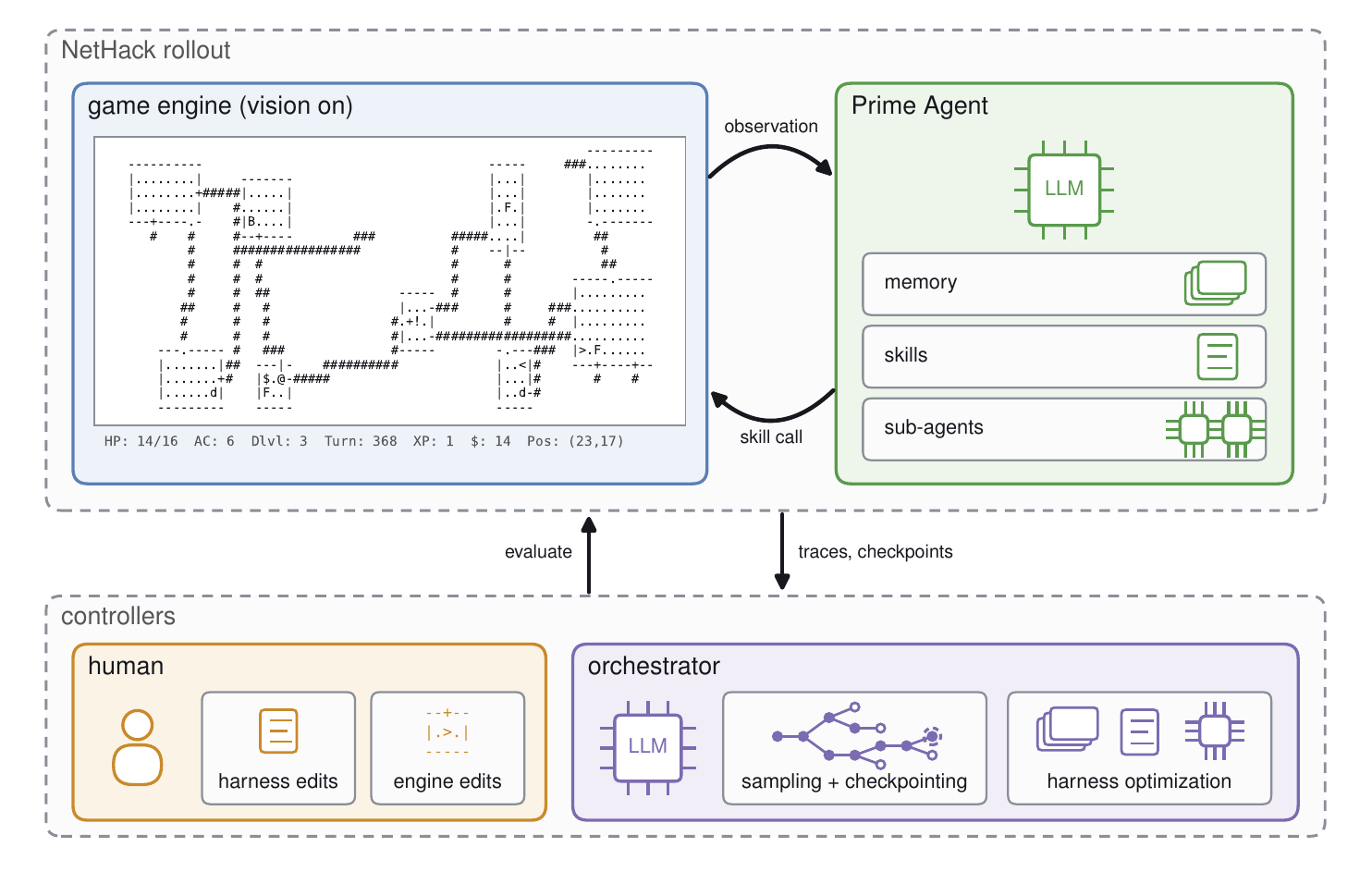}

\caption{\textbf{NetHack Agent Benchmark Diagram.} Architecture to optimize the \baseharness harness on NetHack. \textbf{NetHack Rollout:} An agent interacts with the game engine while writing to and reading from its memory, skills, and sub-agent configurations. \textbf{Human:} Manual edits and ablations used to measure the difficulties caused by various game mechanics. \textbf{Orchestrator:} LLM-based algorithms for optimizing rollouts: \Pae and Continual Harness.} 

\label{fig:loop}

\end{figure}

In \nhp (\autoref{fig:loop}), we replace the agent harness in BALROG with the Claude Code \citep{anthropic2025claudecode} and Prime Agent \citep{primeintellect2026primeagent} command-line interfaces (CLIs), where the game is exposed through the Model Context Protocol (MCP). We define and default to using the \netcore set of skills, which is a reduced set of skills taken from \citet{jeurissen2024playing}. \netcore retains the expressiveness of the original vi controls while compressing up to $50$ actions into a single LLM turn. 

\begin{table}[t]
\centering
\small
\begin{tabular}{ll@{\qquad}ll}
\toprule
Skill & Arguments & Skill & Arguments \\ 
\midrule
\texttt{np\_explore\_level} & (none) &
\texttt{np\_move\_to} & \texttt{x}, \texttt{y} \\ 
\texttt{np\_melee\_attack} & \texttt{x}, \texttt{y} &
\texttt{np\_kick} & \texttt{x}, \texttt{y} \\ 
\texttt{np\_press\_key} & \texttt{key} &
\texttt{np\_apply} & \texttt{item\_letter} (optional) \\ 
\texttt{np\_rest} & \texttt{count} (optional, default $5$) &
\texttt{np\_pray} & (none) \\
\bottomrule \\
\end{tabular}
\caption{\netcore skill set and arguments for the NetHack agent.}
\label{tab:np_core}

\end{table}

\netcore consists of eight skills, each a small program over raw NetHack keys. np\_move\_to() navigates to a target tile using A* and emits movement keys in a single call. Other actions not covered by dedicated skills remain accessible by calling np\_press\_key() with NetHack's key binds (\autoref{tab:np_core}).

Our implementation differs from NetPlay \citep{jeurissen2024playing} in that it allows interrupts. In NetPlay, game prompts are dismissed by a skill internally, hiding the message from the agent. This substitutes the deterministic code's judgment for the model's, instilling a prior towards action. We instead abort at the first game message, ensuring the agent retains full knowledge and control.

\paragraph{Evaluation Metric.}

We introduce BALROG-min (\balmin), defined as $\balmin(d,x) = \min(p_d(d), p_x(x))$, where $d$ and $x$ are the maximum dungeon level (Dlvl) and experience level (XL) attained across a rollout. We use the human-derived progression mappings from \citet{paglieri2025balrog}, where $p_d(d)$ and $p_x(x)$ estimate the probability of eventual ascension among human games that reach dungeon level $d$ or experience level $x$, respectively. The standard BALROG metric, which we denote \balmax, takes the maximum of these two scores instead. 

This metric rewards balanced progression in dungeon depth and experience, as motivated by the joint progression observed in successful human runs (\autoref{fig:progression_ge}). Under \balmax, an agent can increase its score by descending while its experience remains low. Under \balmin, once the experience-based score is the smaller component, further descent alone will not improve the metric.

\paragraph{\PAE.}\label{sec:pae-method}
We introduce \PAE, a checkpointed exploration algorithm inspired by Go-Explore \citep{ecoffet2021first, lu2025intelligent}. During gameplay, we save checkpoints containing both the game state and the sub-agent's conversation context. Between rollouts, an orchestrator receives a summary of the previous rollout and a list of all checkpoints, including their dungeon depth, experience level, health, hunger status, and game score. The orchestrator then selects a checkpoint to resume and provides a high-level plan to append to the sub-agent's context. 

After each rollout, subsequent agents do not have access to the prior traces, tile locations, death causes, or item positions from that rollout beyond the context already stored in a selected checkpoint. Each sub-agent resumes with a summary of their checkpoint and the orchestrator's high-level plan. We restrict information sharing across attempts to the rollout summaries, checkpoint statistics, and high-level guidance available through the orchestrator. We also do not restore the RNG stream, so that an orchestrator cannot accumulate knowledge about their seed.

\section{Experimental Setup}
\label{sec:method}
\paragraph{Modern Evaluation Setup.}

We evaluate GPT-5.6 Sol and GPT-5.6 Luna, Gemini-3.7 Flash, Qwen-3.8 Max, and GLM-5.2 with \baseharness, demonstrating improved efficacy over the original BALROG harness. We use GLM-5.2 for further ablation experiments. 

\paragraph{Failure Mode Probes.}\label{sec:probes}

We probe agents' planning, control, and perception skills by supplying elements of the agent scaffold that embody each of the capabilities and removing obstacles from the environment (\autoref{sec:harness_ablation}). We emphasize that these results are a small subset of the experiments that are now possible with our new game engine. For direct comparability, each ablation is evaluated on $15$ traces, consisting of $5$ seeds with $3$ repetitions each (\autoref{tab:interventions}).

\paragraph{Continual Harness Protocol.}

Each of the harness components described so far is designed and tested by hand. Next, we ask how the model can optimize its own harness by reflecting on its previous gameplay \citep{shinn2023reflexion, zhao2024expel}. We test three configurations of a GEPA-style \citep{khattab2023dspy, agrawal2026gepa} train--reflect--evaluate wrapper over the Continual Harness functionality within Prime Agent. The first is a \emph{memory-only} run, in which only memory entries are persisted between iterations (as opposed to editing \netcore). For the \emph{wiki} run, the orchestrator edits the same memories, but is additionally given two NetHackWiki strategy pages on the early game. The \emph{skills+wiki} run is given the wiki and can edit memory entries and \netcore skills. In each iteration, subagents play the game and propose memory edits, which an orchestrator then approves or modifies. Full details for each variation can be found in \autoref{app:cont-harness-procedure}.

\paragraph{\PAE Evaluation.}

For each rollout, we save checkpoints every $20$ LLM calls, at each change in Dlvl or XL, and upon `save' skill calls. For our evaluations, we allot $30$ rollout attempts, with a scaling study on one of the evaluation seeds using up to $100$ rollout attempts. To better understand the algorithm, we ablate \PAE variants that prevent the orchestrator model from steering agents, selecting checkpoints, or both. These ablations use $15$ attempts (\autoref{tab:ge_five_seeds}). To test generalization, we apply \Pae to Crafter \citep{hafner2022crafter}, TextWorld \citep{cote2018textworld}, and MiniHack \citep{samvelyan2021minihack}.

\section{Results}

\label{sec:results}

\paragraph{Overall Performance.}

\begin{figure}[h!]

\centering 

\includegraphics[width=0.9\linewidth] {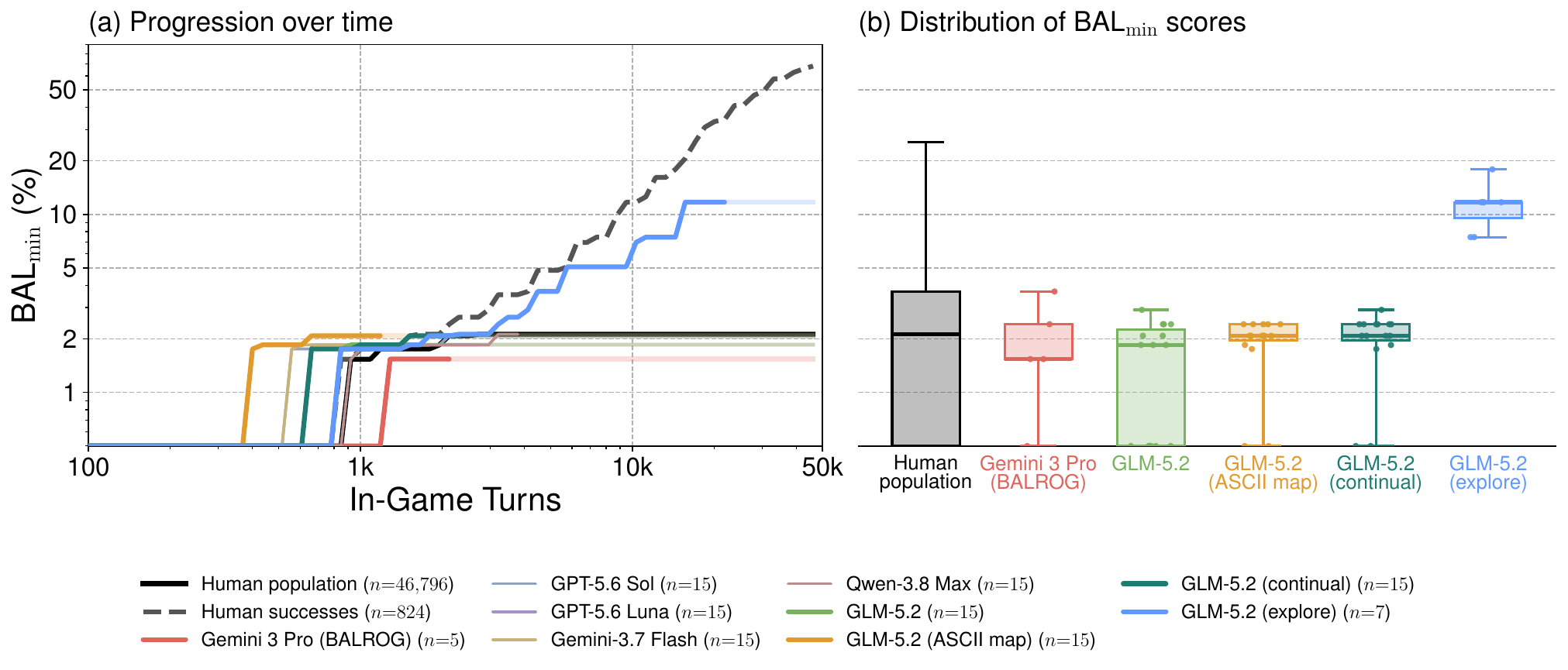}

\caption{\textbf{Progress in NetHack.} \textbf{a)} \balmin against game turns for recent LLMs using the \baseharness, compared to human population, human successes, and prior SOTA (Gemini-3 Pro with BALROG harness). Each curve represents the running maximum of the median \balmin of living rollouts (i.e., we measure the highest median score that can be attained by the model within some number of in-game turns). \textbf{b)} Boxplots show the distribution of \balmin scores for human players, the BALROG SOTA, and our optimized harnesses.}

\label{fig:progression_pair}
\end{figure}
\begin{table}[h!]
\centering\small
\setlength{\tabcolsep}{4.5pt}
\begin{tabular}{lrrrccr}
\toprule
& & \multicolumn{2}{c}{\balmin} & \multicolumn{2}{c}{beats human} & \\
\cmidrule(lr){3-4}\cmidrule(lr){5-6}
Agent & $n$ & mean & median & mean/median & pctile \\
\midrule 
\multicolumn{6}{l}{\emph{Single-attempt evaluations}} \\
Human & $46{,}796$ & $5.41\pm0.06$ & $2.12$ & --- & $52.4$\% \\
\midrule
Gemini-3 Pro (BALROG) & $5$ & $1.84 \pm 0.60$ & $1.54$ & no / no & $30.9$\% \\
\midrule
Prime Agent $+$ \netcore (GLM-5.2)      & $15$ & $1.32 \pm 0.30$ & $1.85$ & no / no  & $41.6$\% \\
\quad GPT-5.6 Sol                              & $15$ & $1.65 \pm 0.23$ & $2.08$ & no / no  & $45.3$\% \\
\quad GPT-5.6 Luna                             & $15$ & $1.50 \pm 0.25$ & $1.85$ & no / no  & $41.6$\% \\
\quad Gemini-3.7 Flash                         & $15$ & $1.47 \pm 0.24$ & $1.85$ & no / no  & $41.6$\% \\
\quad Qwen-3.8 Max                              & $15$ & $1.74 \pm 0.31$ & $2.12$ & no / no  & $52.4$\% \\
\midrule
\multicolumn{6}{l}{\emph{Multi-attempt evaluations}} \\
Best@$30$ (GLM-5.2, 30 attempts) & $3$ & $4.15 \pm 0.46$ & $3.69$ & no / yes & $76.4$\% \\
$+$ explore (GLM-5.2, 30 attempts)              & $7$  & $\mathbf{11.38 \pm 1.33}$ & $\mathbf{11.70}$ & yes / yes& $92.0$\% \\
$+$ explore (GLM-5.2, 100 attempts)             & $3$  & $\mathbf{20.43 \pm 2.52}$ & $\mathbf{17.91}$ & yes / yes& $94.3$\% \\
$+$ explore (fog, GLM-5.2, 30 attempts) & 5  & $6.03 \pm 0.58$ & 5.08 & yes / yes & 85.8\% \\
\bottomrule \\
\end{tabular}
\caption{\textbf{Main Results.} We compare evaluations of the \baseharness with prior state-of-the-art evaluation results from BALROG, as well as human gameplay from NetHack Alt.org (NAO, \citet{hambro2022dungeons}) games. We evaluate GLM-5.2, GPT-5.6 Sol, GPT-5.6 Luna, Gemini-3.7 Flash, and Qwen-3.8 Max with the \baseharness. Among the harness interventions of \mbox{\autoref{sec:harness_ablation}}, `forced revive' performs best (\balmin at $2.64 \pm 0.20$), but fundamentally changes the game rather than the harness$^{\dagger}$. Fog denotes evaluation with fog-of-war enabled. The multi-attempt rows use up to $100$ attempts per game, whereas human games are single-life.} 
\label{tab:superhuman}\label{tab:main}
\par\vspace{0.5em}\parbox{\linewidth}{\footnotesize $^{\dagger}$Forced revive differs from \Pae since revived agents' context will still hold the ``future'' actions and observations that could follow the restored state, whereas a \Pae attempt starts from its checkpoint with only rollout summaries, checkpoint statistics, and the orchestrator's high-level plan carried over.}
\end{table}

We report our main evaluations in \autoref{tab:main} and \autoref{fig:progression_pair}, with expanded results in \autoref{tab:superhuman-full}. The evaluated models reach dungeon levels of up to $8$ on average but only experience levels of $2$--$3$. Qwen-3.8 Max achieves the highest baseline median \balmin of $2.12$\%, matching the human median. Against the BALROG harness inside \nhp, ours scores higher for all three models at $7$--$92\times$ lower cost (\mbox{\autoref{tab:balrog-harness}}). Our traces suggest the agents understand the objective and glyphs of the game, identifying monsters easily. However, this does not prevent them from making catastrophic and irrevocable mistakes (e.g., taking losing fights and descending on low health). Although we default to Prime Agent, we compare to Claude Code in \autoref{app:harness-swap}.

\begin{table}[h!]
\centering\small
\setlength{\tabcolsep}{4pt}
\begin{tabular}{lrrrrrr}
\toprule
& \multicolumn{2}{c}{Median \balmin} & \multicolumn{2}{c}{Median \balmax} & \multicolumn{2}{c}{Mean cost per game} \\
\cmidrule(lr){2-3}\cmidrule(lr){4-5}\cmidrule(lr){6-7}
Model & BALROG & Ours & BALROG & Ours & BALROG & Ours \\
\midrule
DeepSeek V4.1 Flash & $1.81$ & $\textbf{2.25}$ & $2.27$ & $\textbf{6.66}$ & \$$0.99$ & \$$\textbf{0.03}$ \\
GLM-5.2 & $1.75$ & $\textbf{1.97}$ & $2.42$ & $\textbf{5.90}$ & \$$82.61$ & \$$\textbf{0.90}$ \\
Gemini-3.1 Pro & $1.75$ & $\textbf{2.42}$ & $2.42$ & $\textbf{12.56}$ & \$$75.49$ & \$$\textbf{10.87}$ \\
\bottomrule \\
\end{tabular}
\caption{\textbf{BALROG Harness versus Ours.} Single-attempt evaluations inside \nhp with full vision. \balmin and \balmax are reported as percentages. Bolded denotes the better configuration.}
\label{tab:balrog-harness}
\end{table}

\subsection{Environment and Interface Ablations}\label{sec:harness_ablation}
We consider three main capabilities for evaluating behaviors of LLMs. \emph{Planning} focuses on formulating and pursuing goals beyond the next action, \emph{control} is the ability to reliably interact with the game, and \emph{perception} concerns identification of the game state from observations. We test model weaknesses by removing various obstacles representative of each capability. 
\begin{table}[h!]
\centering\small

\begin{tabular}{lccccc}
\toprule
Intervention & $n$ & Dlvl & XL & \balmax & \balmin \\
\midrule
Prime Agent + \netcore          & $15$ & $8.0 \pm 0.9$  & $2.33$ & $9.96 \pm 2.19$  & $1.32 \pm 0.30$ \\
\midrule
Advisory descent gate           & $15$ & $6.5 \pm 0.7$  & $2.93$ & $5.73 \pm 1.17$  & $1.79 \pm 0.25$ \\
Forced revive on death & $15$ & $\boldsymbol{10.3 \pm 0.8}$ & $\boldsymbol{4.20}$ & $\boldsymbol{15.48 \pm 2.58}$ & $\boldsymbol{2.64 \pm 0.20}$ \\
Locked doors removed            & $15$ & $7.3 \pm 0.7$  & $2.73$ & $7.49 \pm 1.67$  & $1.76 \pm 0.25$ \\
ASCII map every turn             & $15$ & $7.7 \pm 0.7$  & $2.93$ & $8.50 \pm 1.66$  & $1.88 \pm 0.20$ \\
JSON map every turn            & $15$ & $6.4 \pm 0.7$  & $2.13$ & $5.70 \pm 1.30$  & $1.43 \pm 0.23$ \\
\bottomrule \\
\end{tabular}
\caption{\textbf{Harness Interventions.} Using \baseharness with GLM-5.2 as the control, we show results with modifications to the harness and engine. Each row shows evaluations on a fixed set of $5$ seeds $\times 3$ repetitions. \balmax and \balmin are aggregations of the human-derived Dlvl and XL progression scores. Directionally, ablations improve \balmin, while four of the five lower \balmax.}
\label{tab:interventions}
\end{table}

\paragraph{Decision-making Gates (planning).}We add heuristic-based gates that interrupt tool calls and request confirmation when an agent attempts to descend while underleveled relative to successful human games, or attack an enemy while below one-third of maximum health. After receiving a warning, the agent declines the descent in $44$\% of cases, but gains an experience level before retrying in only $2$\% of cases. Overall, mean experience level rises from $2.33$ to $2.93$, leading \balmin to increase from $1.32$\% to $1.79$\% ($+36$\%).

\paragraph{Revival + Rollback (planning).}Instead of making a gate prior to potential mistakes, we test out how a model responds to and recognizes the mistakes after they occur by providing an $n$-step rollback skill using state checkpointing. We also provide automated rollbacks upon death, where a run is now declared `finished' upon the third death of a model in a single dungeon level. This leads to the best results under all metrics at depth $10.3 \pm 0.8$ and \balmin $2.64$ ($+100\%$). Due to the success of these attempts, we extend this strategy in \autoref{sec:go-explore}. 

\paragraph{Unlocking Doors (control).}To test the marginal benefit of improving control, we initialize all doors as unlocked\footnote{Standard doors are all marked as unlocked, but secret doors and doors on special floors remain randomized.}. This reduces one source of control friction, and we find that \texttt{np\_kick()} calls fall from $4.9$\% to $3.9$\% of all tool calls. Affecting $1\%$ of tool calls corresponds to an improvement to $1.76$ \balmin ($+33\%$), suggesting that improving control is a very promising area of \nhp.

\paragraph{Streamed Observations (perception).} Our harness only refreshes dungeon maps when requested, to reduce redundant tokens\footnote{The number of ASCII glyphs that change on any given turn is typically small ($\sim 5$).}. However, we observed $9.7\%$ of \texttt{melee\_attack(x,y)} tool calls occurring on empty tiles (where a monster used to be). We test out providing the map on every turn. In this case, misfires fall to $2.4$\% when the map is formatted as ASCII and to $0$\% when a JSON map is provided. We give examples of map formats in \autoref{app:obs}. \balmin slightly changes by $+0.11$ points with JSON and $+0.56$ with ASCII. However, the drop in misfires suggests that the observation format still affects the reliability of agents.

\subsection{Continual Harness Optimization}
\label{sec:continual}
\begin{table}[h!]
\centering\small
\begin{tabular}{lccccc}
\toprule
Condition & $n$ & Dlvl & XL & \balmax & \balmin  \\
\midrule
Prime Agent + \netcore      & $15$ & $\mathbf{8.00 \pm 0.88}$ & $2.33 \pm 0.36$ & $\mathbf{9.96 \pm 2.19}$ & $1.32 \pm 0.30$  \\
Continual, memory-only  & $15$ & $7.27 \pm 0.87$ & $2.47 \pm 0.31$ & $8.01 \pm 1.98$ & $1.55 \pm 0.26$  \\
Continual, $+$ wiki     & $15$ & $5.27 \pm 0.64$ & $\mathbf{3.13 \pm 0.31}$ & $3.73 \pm 0.86$ & $\mathbf{1.96 \pm 0.22}$ \\
Continual, $+$ skills    &  $5$ & $3.20 \pm 0.58$ & $2.40 \pm 0.68$ & $2.00 \pm 0.23$ & $1.26 \pm 0.52$ \\
\bottomrule \\
\end{tabular}
\caption{\textbf{Continual Harness Evaluations.} Each row denotes a specific setup for running Continual Harness for $10$ iterations. Each cell reports the average as well as standard error of the mean. Dlvl and XL represent the maximum dungeon level and experience level attained during the run, and \balmax and \balmin represent the maximum and minimum BALROG progression metrics. }
\label{tab:heldout-pooled}
\end{table}

\autoref{tab:heldout-pooled} reports the held-out evaluations for each configuration. In both reflection-only configurations \balmin rises, but skill-editing capability decreases both \balmin and \balmax.

\paragraph{Continual Harness.} For both Memory-Only and Wiki-Based Reflection variants, the model focuses on correcting factual errors in its traces. The most frequent edits adjust numerical boundaries for guidance (e.g., modifying `never descend $2$ or more levels without XP gain' to `never descend unless XL increased since last descent'). The model empirically only makes changes addressing one issue at a time to isolate the effect of its changes. Continual harness with memory results in \balmin $1.55 \pm 0.26$. With wiki access during continual harness, \balmin increases to $1.96$.

When allowed to edit \netcore, the orchestrator creates longer-horizon tools, including a skill intended to descend an entire dungeon level. Rollout agents abandon these skills after failures, limiting the feedback available for subsequent edits (\autoref{app:cont-harness-eval-curve}). This configuration achieves $1.26\%$ \balmin, compared with $1.96$ for memory and wiki access without skill editing. 

\subsection{\PAE}\label{sec:go-explore}
\begin{table}[h!]
\centering
\small
\setlength{\tabcolsep}{4pt}
\begin{tabular}{lrrrrr}
\toprule
\textbf{a) Averaged over Five Seeds} & $n$ & \balmin & \balmax & Max Dlvl & Max XL \\
\midrule
Best@$30$ & $3$ & $4.15 \pm 0.46$ & $25.86 \pm 7.60$ & $15.0 \pm 3.5$ & $6.3 \pm 0.3$ \\
\PAE, $30$ attempts & $7$  & $\mathbf{11.38 \pm 1.33}$ & $\mathbf{34.66 \pm 3.19}$ & $\mathbf{18.4 \pm 1.5}$ & $\mathbf{8.6 \pm 0.3}$ \\
\midrule
\textbf{b) Single-Seed Scaling}  & & & & & \\ 
\midrule
GLM-5.2, single life     & $3$ & $1.50 \pm 0.76$           & $16.31 \pm 6.98$          & $10.0 \pm 2.5$ & $2.7 \pm 0.9$ \\
\PAE, $30$ attempts  & $3$ & $12.36 \pm 3.04$          & $38.43 \pm 1.26$          & $20.3 \pm 0.9$ & $9.0 \pm 0.6$ \\
\PAE, $100$ attempts & $3$ & $\mathbf{20.43 \pm 2.52}$ & $\mathbf{44.18 \pm 3.38}$ & $\mathbf{23.3 \pm 1.5}$ & $\mathbf{10.3 \pm 0.3}$ \\
\midrule
\textbf{c) \PAE Ablations} & & & & & \\ 
\midrule
Best@$15$ & $3$ & $4.15 \pm 0.46$ & $\mathbf{25.86 \pm 7.60}$ & $\mathbf{15.0 \pm 3.5}$ & $6.3 \pm 0.3$ \\
No Selection + No Guidance & $5$ & $2.45 \pm 0.30$ & $5.28 \pm 1.86$ & $6.0 \pm 1.2$ & $4.6 \pm 0.4$ \\
No Selection + Guidance & $5$ & $2.81 \pm 0.99$ & $5.50 \pm 1.77$ & $5.2 \pm 1.6$ & $5.2 \pm 1.0$ \\
Selection + No Guidance & $5$ & $4.21 \pm 0.35$ & $15.88 \pm 4.39$ & $10.6 \pm 1.4$ & $6.4 \pm 0.2$ \\
\PAE, $15$ attempts & $5$ & $\mathbf{9.53 \pm 1.38}$ & $21.56 \pm 4.35$ & $13.0 \pm 1.8$ & $\mathbf{8.4 \pm 0.4}$ \\
\bottomrule \\
\end{tabular}
\caption{
\textbf{\PAE Results.} \textbf{a)} Averaged \Pae results with $30$ attempts as compared to Best@$30$, on a fixed set of five evaluation seeds; \textbf{b)} We scale \Pae to $100$ attempts on one seed, showing the effect of scaling test-time compute. \textbf{c)} Ablations on the evaluation seeds without an orchestrator to provide guidance and select a checkpoint, with $15$ attempts. All values are means $\pm$ standard error over runs. }
\label{tab:ge_five_seeds}
\end{table}

\begin{wraptable}[9]{r}{0.33\textwidth}
\vspace{-1.2em}
\centering\small
\begin{tabular}{rrr}
\toprule
$k$ & Best@$k$ & \PAE \\
\midrule
$5$ & $2.84$ & $\mathbf{4.61}$ \\
$10$ & $3.26$ & $\mathbf{7.45}$ \\
$15$ & $4.15$ & $\mathbf{11.70}$ \\
\bottomrule
\end{tabular}
\caption{\textbf{Best@$k$ versus \PAE.} \balmin (\%) with GLM-5.2, seeds $0$--$2$.}
\label{tab:bestk}
\vspace{-0.8em}
\end{wraptable}
In \autoref{tab:ge_five_seeds}, \Pae with GLM-5.2 beats the \baseharness{} (\mbox{\autoref{tab:main}}) by $8.6\times$ on \balmin and $3.48\times$ on \balmax using $30$ attempts. It reaches $34.66$ \balmax and $11.38$ \balmin on average, corresponding to Dlvl $18.4 \pm 1.5$ with XL $8.6 \pm 0.3$. In \autoref{fig:progression_pair}, we find that progress matches human progress through $10$k in-game turns on \balmin but still trails human performance as turns increase. The orchestrator observes hunger and health statistics when selecting checkpoints and guiding rollouts. An example can be found in \autoref{app:pae}. \Pae exceeds Best@$k$, the best of $k$ independent games, by $1.6$--$2.8\times$ (\autoref{tab:bestk}).

We scale the experiments to $100$ rollouts on one of the evaluation seeds in \autoref{tab:ge_five_seeds}, finding that performance improves with the larger budget in this single-seed comparison. At $100$ attempts, dungeon level increases by $3.0$ and XL by $1.3$. These levels are consequential in the game, so both metrics increase significantly. The best run by \balmin reaches $25.48$ (Dlvl~$23$ at XL~$11$), while the deepest run reaches Dlvl~$26$ at XL~$10$, for a \balmax of $50.68$.

Section c of \autoref{tab:ge_five_seeds} shows that removing guidance reduces \balmin from $9.53$ to $4.21$, while removing selection and defaulting to resuming the last checkpoint reduces \balmin to $2.81$. Removing both yields $2.45$. The highest mean performance is attained when both are combined, but the ablation suggests that guidance is most effective when an orchestrator can already select a starting checkpoint.

\begin{figure}[h!]
\centering
\includegraphics[width=0.85\linewidth]{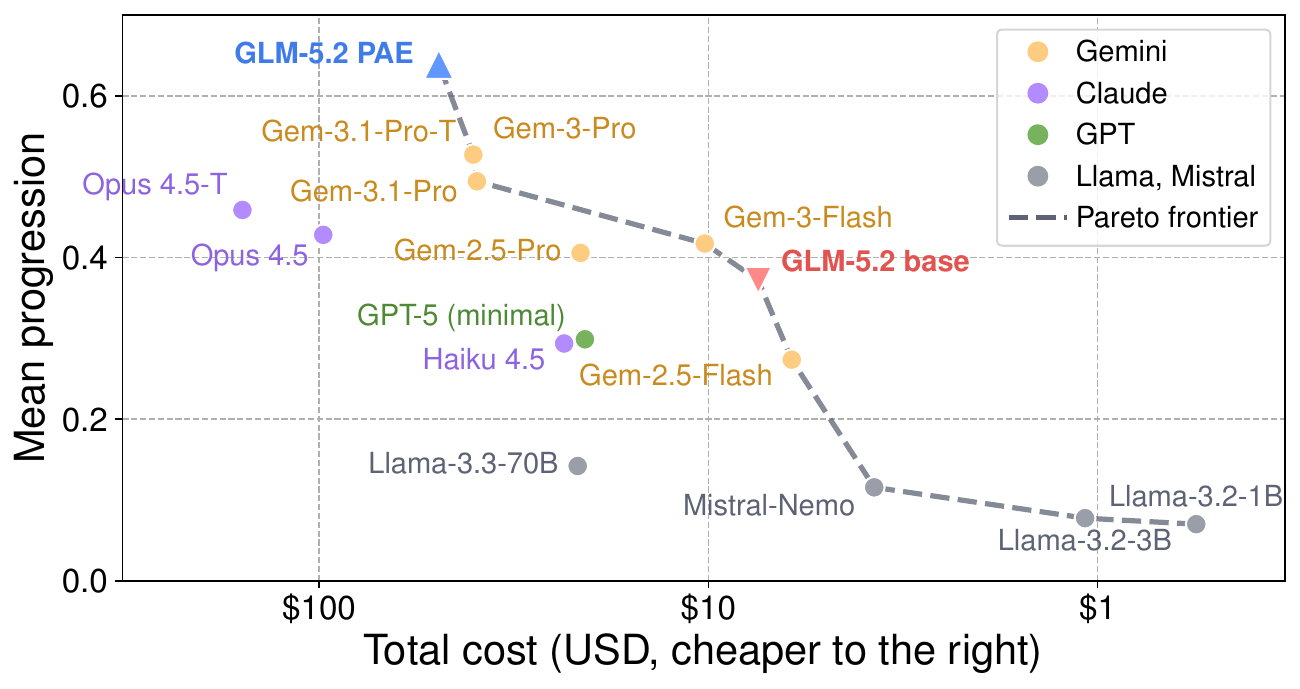}
\caption{\textbf{Cost Against Performance.} Mean progression over MiniHack, TextWorld, and Crafter against total cost summed over the three games. The dashed line is the Pareto frontier.}
\label{fig:balrog-pareto}
\end{figure}

We verify these results transfer to the fog-of-war version of NetHack, and attain an average of $30.93\% \pm 4.93$ \balmax and $6.03\% \pm 0.58$ \balmin across five seeds. For comparison, the strongest entry on the BALROG leaderboard, GPT-6 Astra with a single life, reaches $13.24$\% \balmax and $4.03$\% \balmin \citep{paglieri2025balrog}, while our runs use up to $30$ attempts per seed. We report results on the three additional environments in \autoref{tab:generalization} and \autoref{fig:balrog-pareto}. Compared to a single life, \Pae substantially improves scores across all games.

\begin{table}[h!]
\centering\small
\setlength{\tabcolsep}{5pt}
\begin{tabular}{lrrr}
\toprule
Suite & Crafter & TextWorld & MiniHack \\
\midrule
$n$      & $10$    & $30$      & $40$ \\
Base     & $0.545$ & $0.420$   & $0.150$ \\
PAE      & $0.659$ & $0.933$   & $0.325$ \\
$\Delta$ & $+0.114$ & $+0.514$ & $+0.175$ \\
$p$      & $0.004$ & $<10^{-5}$ & $0.008$ \\
\bottomrule \\
\end{tabular}
\caption{\textbf{\Pae Outside NetHack.} Evaluations on Crafter, TextWorld, and MiniHack.}
\label{tab:generalization}
\end{table} 

\section{Discussion}\label{sec:limitations}
Both point-ablations and continual harness results suggest that the behavior of agents can be steered by inserting domain knowledge into the agent's context. Across harness experiments, we find that behavioral changes allow \balmin to increase, yet decrease \balmax (\autoref{tab:interventions}), consistent with the hypothesis that \balmax over-indexes on short-term strategies while \balmin does not. \autoref{fig:progression_ge} also shows that the models we evaluate overprioritize increasing Dlvl and diverge from the IQR of successful human traces early on, unlike \Pae traces. 

Future work may consider integrating a further optimized set of skills or skill-editing capabilities into the \PAE algorithm to further improve performance. Another promising direction of work is to use \Pae to generate high-quality data for imitation learning. In the past, imitation learning has been limited due to the low quality of AutoAscend data \citep{tuyls2023scaling}. With \Pae, stronger traces could lead to much better models. 

\section{Conclusion}
We introduce \nhp, a configurable NetHack engine that supports checkpointing, custom observation and action interfaces, and modern agent harnesses. These capabilities enable controlled interventions on the game and checkpointed exploration through \PAE. We also define \balmin, a metric which rewards balanced dungeon depth and experience level. With \PAE, GLM-5.2 reaches $11.38$\% \balmin with full vision and $6.03$\% with fog-of-war, compared with $4.03$\% for the strongest single-life entry on the BALROG leaderboard. We observe a $71\%$ score increase when applying \PAE to MiniHack, Crafter, and TextWorld, suggesting that checkpointed exploration generalizes across game environments. Together, \nhp and \PAE provide infrastructure and a search method for continuing to study and improve long-horizon agent behavior on NetHack.

\section*{Responsible-use statement}
We contribute NetHack evaluation infrastructure and \Pae, a meta-agent whose orchestrator selects checkpoints and directs sub-agents. Experiments run in a sandboxed engine with no network access or external tools. The authors are not aware of any concerning societal impacts of the proposed work.


\bibliographystyle{plainnat}

\bibliography{main}

\newpage
\appendix





\counterwithin{table}{section}
\counterwithin{figure}{section}
\setcounter{table}{0}
\setcounter{figure}{0}
{\huge\bfseries Appendix}\par
\vspace{0.5cm}
\begingroup
\hypersetup{linkcolor=black}
\etoctoccontentsline{part}{}
\etocstandardlines
\etocsettocstyle{}{}
\etocsetnexttocdepth{subsection}
\localtableofcontents
\endgroup
\newpage

\section{Environment Comparisons}
\label{app:engine}
\autoref{tab:engine-compare} compares the capabilities of our environment versus NLE. 
\autoref{tab:knobs} lists all $17$ knobs supported by the game engine. \emph{Generation} knobs are consumed when a floor is built and therefore take effect at \texttt{reset()} time, and \emph{live} knobs are read each turn and may be changed mid-episode. Unless noted, values are multiplicative scalars in which 1.0 is vanilla behavior, 0.5 halves and 2.0 doubles; absolute-valued knobs are marked. Separately from the knobs, $13$ bounds-checked state edits set the hero's HP, maximum HP, gold, experience level, hunger, attributes, and luck at run time, and the hero can be moved to any dungeon level. \autoref{tab:np_core} reports our default skills.

\begin{table}[H]
\centering\small
\begin{tabular}{llll}
\toprule
Capability & NLE & MiniHack & Ours \\
\midrule
Full NetHack & yes & no (sub-tasks) & yes \\
Environments per process & 1 & 1 & thousands \\
Save / restore game state & no & no & yes (in $O$(1) turns) \\
Branch a state into $n$ futures & no & no & yes \\
Edit hero stats / depth at run time & no & partial (task setup) & yes ($13$ fields + depth) \\
Tune generation parameters & no & task-authored & $6$ knobs \\
Tune combat / vision / spawns & no & partial & $11$ live knobs \\
Serialize and transplant a level & no & no & yes \\
Observation formats & 1 & 1 & 12 \\
Action surfaces & 1 (keys) & 1 (keys) & 3 (keys / NetPlay / NetCore) \\
Code-mode actions & no & no & yes (sandboxed Python) \\
Introspectable obs \& action specs & no & no & yes \\
Seed-paired ablation harness & no & no & yes \\
\bottomrule \\ 
\end{tabular}
\caption{\textbf{Environment Comparisons.} Capability comparison of environment infrastructure (not task difficulty). MiniHack \citep{samvelyan2021minihack} composes simplified sub-tasks from NetHack's level language; every configuration in our environment is the full game with a parameter changed.}
\label{tab:engine-compare}
\end{table}

\begin{table}[H]
\centering\small
\setlength{\tabcolsep}{3.6pt}
\begin{tabular}{@{}llll@{}}
\toprule
Knob & Class & Default & Effect \\
\midrule
\texttt{room\_density} & generation & 1.0 & Caps the number of rooms per floor at $40\times$ the value \\
\texttt{room\_size} & generation & 1.0 & Random part of each room's width and height \\
\texttt{corridor\_connectivity} & generation & 1.0 & Number of extra corridor joins between rooms \\
\texttt{trap\_density} & generation & 1.0 & Per-room trap rate \\
\texttt{locked\_door} & generation & 1.0 & Chance that a closed door is locked (vanilla 1 in 6) \\
\texttt{mob\_spawn} & generation & 1.0 & Chance of a sleeping monster in each room (vanilla 1 in 3) \\
\midrule
\texttt{vision\_radius} & live & 0.0 \emph{abs} & Hard sight limit in cells; 0 is vanilla \\
\texttt{reveal\_map} & live & 0.0 & If 1.0, removes fog of war \\
\texttt{dmg\_to\_player\_scale} & live & 1.0 & Damage dealt by monsters to the hero \\
\texttt{dmg\_by\_player\_scale} & live & 1.0 & Damage dealt by the hero to monsters \\
\texttt{player\_hp\_scale} & live & 1.0 & HP gained per level-up \\
\texttt{hp\_regen\_scale} & live & 1.0 & HP restored per natural regeneration tick \\
\texttt{hunger\_rate\_scale} & live & 1.0 & Nutrition consumed per turn \\
\texttt{xp\_gain\_scale} & live & 1.0 & Experience gained \\
\texttt{ongoing\_spawn\_scale} & live & 1.0 & Rate of random monster spawns during play \\
\texttt{monster\_speed\_scale} & live & 1.0 & Monster movement per turn (pets included) \\
\texttt{monster\_difficulty\_scale} & live & 1.0 & Difficulty used to pick new monsters (also shapes a new floor) \\
\bottomrule \\
\end{tabular}
\caption{\textbf{Difficulty tuning knobs.} All $17$ knobs in the engine. Generation knobs apply at level creation, and live knobs may be changed at any point during an episode. Values are multiplicative scalars unless marked \emph{abs}.}
\label{tab:knobs}
\end{table}

\newpage 

\section{Observation Formats}
\label{app:obs}

\begin{figure}[H]
\centering
\includegraphics[width=\linewidth]{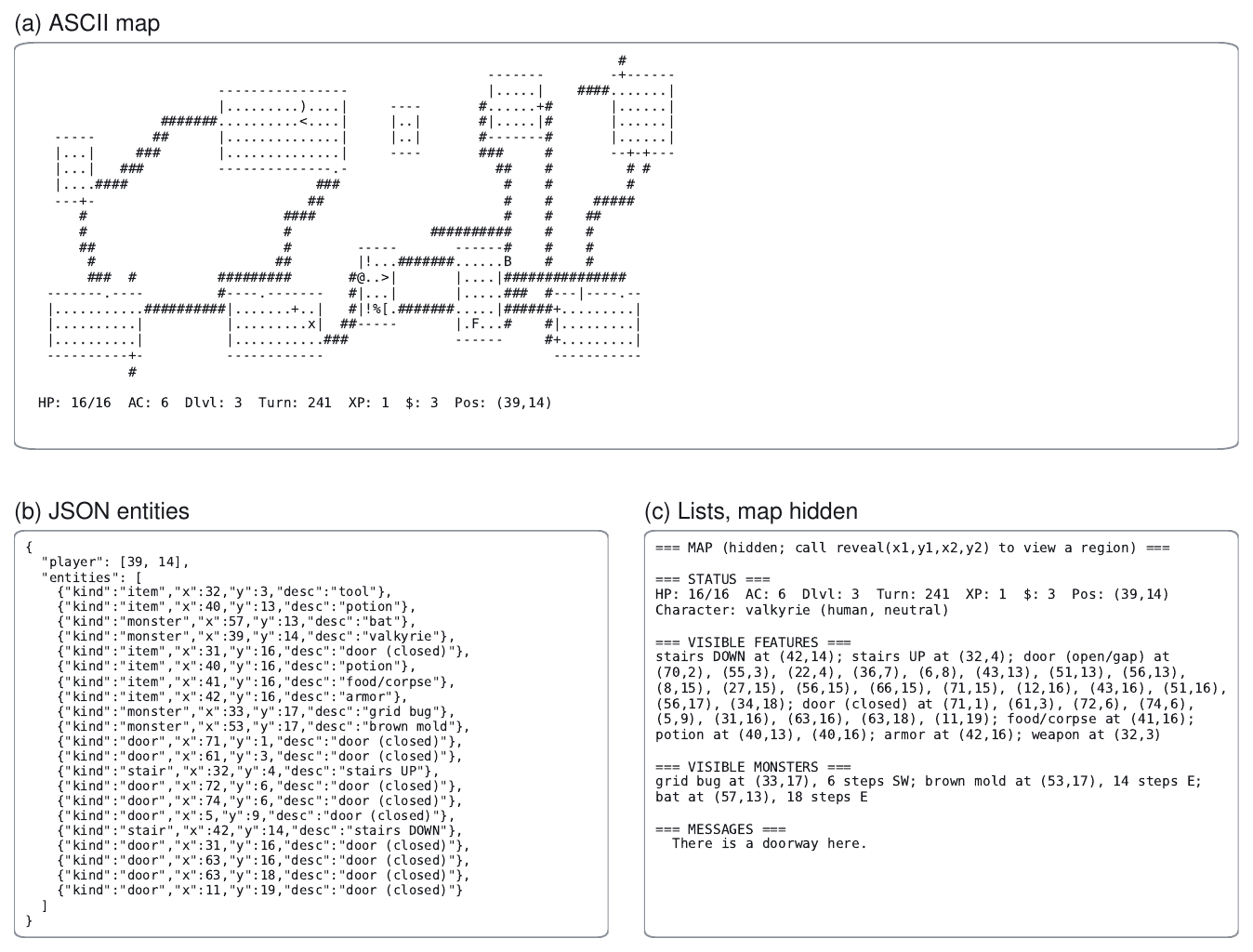}
\caption{\textbf{Observation Encodings.} (a) The ASCII map from NetHack. (b) JSON entities in the grid. (c) Standard output when the map is not refreshed.}
\label{fig:encodings}
\end{figure}

\newpage 
\section{Expanded General Results}\label{app:cont-harness-skill}

\begin{table}[H]
\centering\tiny\setlength{\tabcolsep}{3pt}
\resizebox{\linewidth}{!}{%
\begin{tabular}{l r r rrrrr rr rr}
\toprule
& & Gemini-3 & \multicolumn{5}{c}{Prime Agent $+$ \netcore} & \multicolumn{4}{c}{GLM-5.2 with modifications} \\
\cmidrule(lr){4-8}\cmidrule(lr){9-12}
& Human & Pro & GLM-5.2 & Sol & Luna & Flash & Qwen & harness$^{*}$ & cont./wiki & explore @ $30$ & explore @ $100$ \\
\midrule
$n$ & $46{,}796$ & $5$ & $15$ & $15$ & $15$ & $15$ & $15$ & $15$ & $15$ & $7$ & $3$ \\
\midrule
Dlvl & $6.48$ & $5.60 \pm 1.94$ & $8.00 \pm 0.88$ & $6.47 \pm 0.54$ & $5.53 \pm 0.55$ & $8.33 \pm 0.72$ & $4.73 \pm 0.88$ & $7.73 \pm 0.74$ & $5.27 \pm 0.64$ & $18.43 \pm 1.53$ & $23.33 \pm 1.45$ \\
XL & $5.04$ & $3.40 \pm 0.81$ & $2.33 \pm 0.36$ & $2.67 \pm 0.30$ & $2.27 \pm 0.30$ & $2.20 \pm 0.26$ & $3.40 \pm 0.41$ & $2.93 \pm 0.27$ & $3.13 \pm 0.31$ & $8.57 \pm 0.30$ & $10.33 \pm 0.33$ \\
\midrule
\balmax mean & $8.05$ & $6.77 \pm 3.59$ & $9.96 \pm 2.19$ & $5.28 \pm 1.00$ & $3.79 \pm 0.61$ & $9.80 \pm 1.80$ & $4.56 \pm 1.10$ & $8.50 \pm 1.66$ & $3.73 \pm 0.86$ & $34.66 \pm 3.19$ & $44.18 \pm 3.38$ \\
\balmax median & $2.91$ & $2.12$ & $6.96$ & $3.54$ & $3.54$ & $9.77$ & $2.42$ & $9.77$ & $2.65$ & $37.90$ & $42.58$ \\
\balmin mean & $5.41$ & $1.84 \pm 0.60$ & $1.32 \pm 0.30$ & $1.65 \pm 0.23$ & $1.50 \pm 0.25$ & $1.47 \pm 0.24$ & $1.74 \pm 0.31$ & $1.88 \pm 0.20$ & $1.96 \pm 0.22$ & $11.38 \pm 1.33$ & $20.43 \pm 2.52$ \\
\balmin median & $2.12$ & $1.54$ & $1.85$ & $2.08$ & $1.85$ & $1.85$ & $2.12$ & $2.08$ & $2.08$ & $11.70$ & $17.91$ \\
\bottomrule \\
\end{tabular}}
\caption{\textbf{Expanded Main Results.} We compare evaluations of the \baseharness with prior state-of-the-art evaluation results from BALROG, as well as human gameplay from NetHack Alt.org (NAO, \citet{hambro2022dungeons}) games that ran to a terminal state. We evaluate GLM-5.2, GPT-5.6 Sol, GPT-5.6 Luna, Gemini-3.7 Flash, and Qwen-3.8 Max with the \baseharness. $^{*}$We report the best harness intervention that leaves the game itself unchanged, the ASCII map ablation of \autoref{sec:harness_ablation}. `Forced revive' performs better (\balmin at $2.64 \pm 0.20$), but fundamentally changes the game rather than the harness.}
\label{tab:superhuman-full}
\end{table}

\begin{figure}[H] 
\centering
\includegraphics[width=\linewidth]{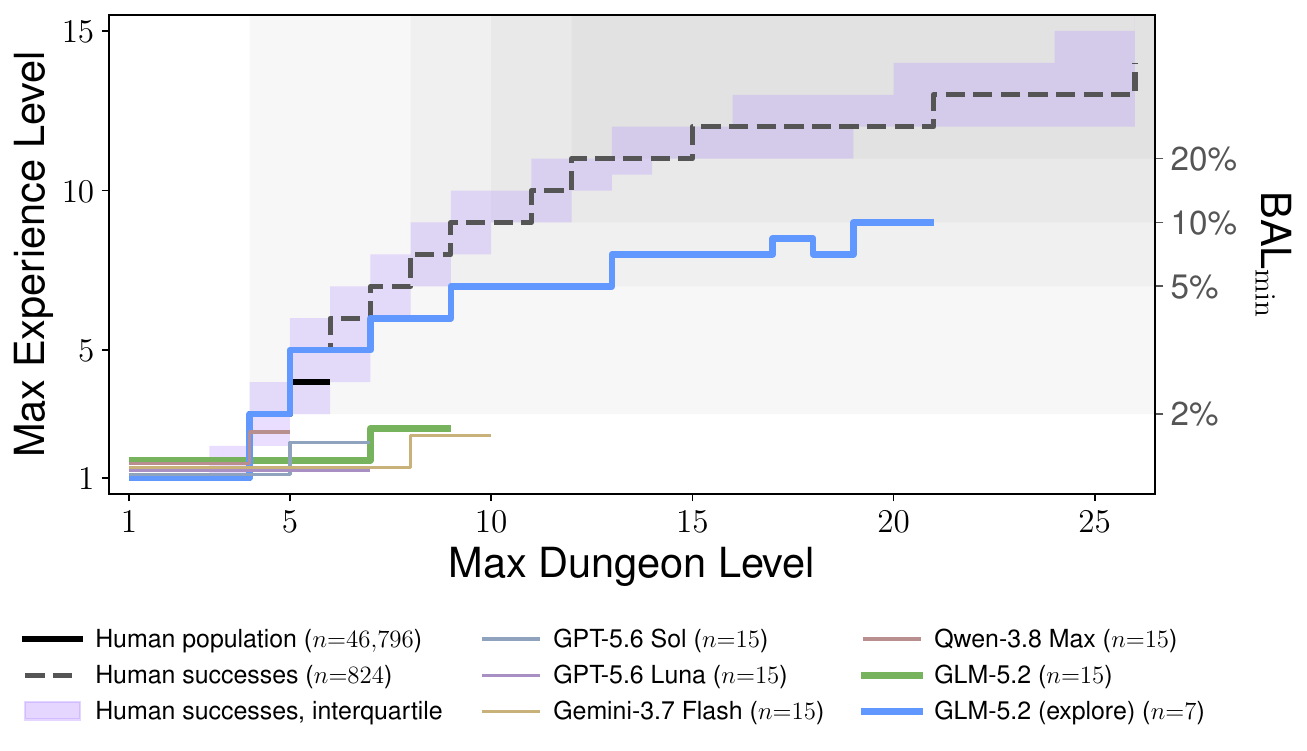}
\caption{\textbf{Leveling vs.\ Descending Strategy Profile.} For each model, we plot the median \balmin trajectory's progress through the trace. Models disproportionately prioritize dungeon level over increasing experience. \Pae strays from the human interquartile range (IQR) later.}
\label{fig:progression_ge}
\end{figure}

\section{Continual Harness Progression}
\label{app:cont-harness-eval-curve}
\begin{figure}[H]
\centering
\includegraphics[width=\linewidth]{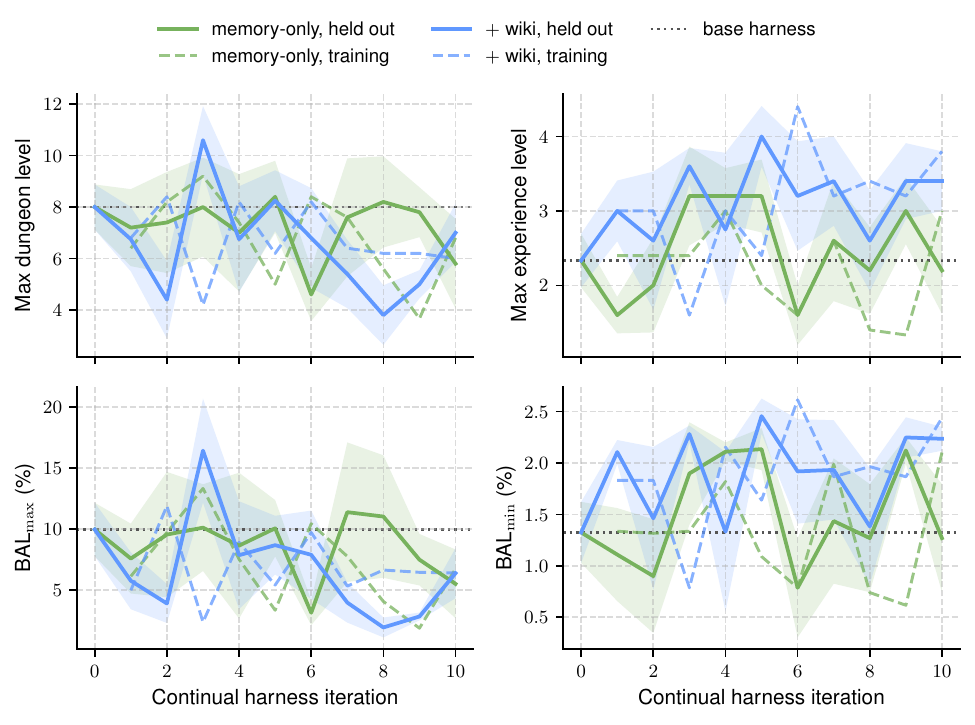}
\caption{\textbf{Continual Harness Metrics.} Max Dlvl, XL, \balmax, and \balmin for the \textit{memory} and \textit{memory+wiki} Continual Harness runs. Held out denotes seeds 0--4 and training denotes seeds 6--10.}
\label{fig:cont-curve}
\end{figure}

\newpage

\section{\PAE Trace}\label{app:pae}

\begin{figure}[t]
\centering
\includegraphics[width=\linewidth]{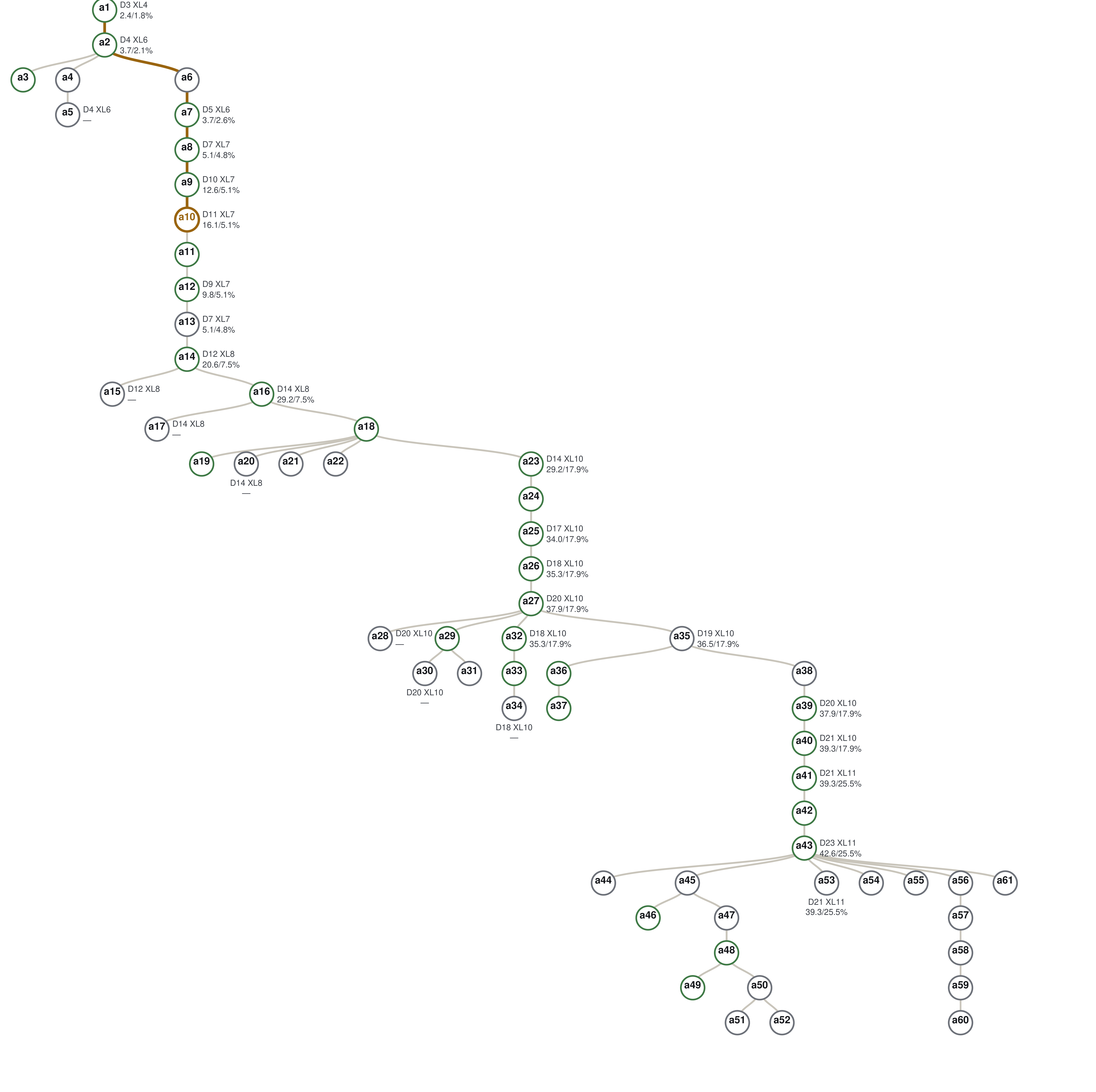}
\caption{\textbf{\PAE Attempt Tree.} Each node is one attempt and is marked with (Dlvl, XL) on top and \balmax / \balmin below. Edges point from resumed checkpoints to their ending state. The golden node marks the node selected in the text examples.}
\label{fig:pae-tree}
\end{figure}

\autoref{fig:pae-tree} shows an attempt tree for \Pae. Below, we provide one round of the loop including 1) the orchestrator's analysis and directive, 2) the prompt served to the rollout agent, and 3) the rollout agent's own reasoning under that directive. Across attempts, the orchestrator reads only rollout summaries and the checkpoint archive (depth, experience level, health, hunger, and the depth at which earlier attempts from a checkpoint died), as in the analysis below. It does not see traces, tile locations, or item positions, and the rollout agent receives only the directive and the context saved with its checkpoint. Instead, in forced revive and rollback, the agent keeps the fine-grained actions and observations that followed the restored state, leading to save-scumming behavior.

\paragraph{Orchestrator Analysis.} The orchestrator reads attempt 9's outcome and the archive, rejects the deepest checkpoint, and resumes from an intermediate checkpoint during attempt 9's rollout.

\begin{lstlisting}
=== ORCHESTRATOR: round 10 selection ===

**Analysis:** Attempt 9 was hugely productive -- reached dlvl 10, up
from dlvl 7. But the hero is now under-levelled by 2 (XL 7 at dlvl 10,
winners are XL 9). The death spiral on dlvl 10 (c120->c122 !Weak->c123
!Weak 14HP) shows the hero went too deep too fast without enough
experience. The right move is NOT to resume from the deepest point.
c120 is Hungry at 86% HP on a floor that killed the hero. Instead,
I'll step back to c112 -- dlvl 8, XL 7, 70/70 full HP, Normal food.
This is exactly the "slow is not failing" scenario -- the hero needs
to catch up on experience.

{"checkpoint": "c112",
 "directive": "You are under-levelled for your depth -- stay on this
   floor and kill monsters one at a time in corridors until you reach
   XL 8 or 9 before descending further. [...] Do not go down the
   stairs until you have gained at least one experience level.",
 "rationale": "the hero rushed to dlvl 10 at XL 7 and died -- farming
   XP here to reach XL 8-9 before descending is the correction."}
\end{lstlisting}

\paragraph{Prompt for the Rollout Agent.} The rollout agent is provided the directive as well as checkpoint contextualization, in order to help diversify.

\begin{lstlisting}[keepspaces=true]
=== ROLLOUT AGENT: first observation, attempt 10 ===

[ORCHESTRATOR DIRECTIVE for this attempt: You are under-levelled for
 your depth -- stay on this floor and kill monsters one at a time in
 corridors until you reach XL 8 or 9 before descending further. [...]]

[RESUMED FROM CHECKPOINT 112 ('auto call_421') -- you are NOT starting
 fresh. Dlvl 8, XL 7, HP 70/70, game turn 9104.
 Why it was saved: automatic checkpoint: 20 LM calls elapsed]

CHECKPOINT ARCHIVE: 123 saved state(s) in 120 distinct positions.
   id    from  Dlvl  XL  dXL    HP   food    turn  tried
   c1    root     1   1   .  16/16  Normal      1  1: died@D3
   c8      c7     1   1   .  13/16  Normal   1143  -
   [...]
\end{lstlisting}

\paragraph{Rollout Agent Reasoning.} The agent considers how to implement the directive given to it.

\begin{lstlisting}
=== ROLLOUT AGENT: reasoning, turn 156, Dlvl 8 ===

I found the down stairs! `>` at (33,17)! But the directive says I
should stay on this floor and gain XP before descending. I'm at XL 7
and need to reach XL 8 or 9.

However, I've been spending a LOT of turns on this floor without
gaining any XP. Let me think about my options:
1. Stay and fight monsters for XP - I've had trouble catching monsters
2. Descend now - the directive says to gain at least one level

Actually, let me try to fight some monsters. I've seen various
monsters appear (housecat, lynx, neanderthal, Mordor orc) but they
keep moving before I can attack them. Let me be more aggressive
about hunting monsters. [...]
\end{lstlisting}

\FloatBarrier
\section{Continual Harness Procedure}\label{app:cont-harness-procedure}

In each iteration $t$, five subagents independently play a game of NetHack, with each rollout having its own seed, work directory, and private copy of the memory store from the conclusion of iteration $t-1$. Once the runs complete, the orchestrator session, a separate Prime Agent process, reads the finished traces and issues create/update/delete edits against the merged store. The orchestrator is additionally given a seed-matched scoreboard of every previous iteration together with its own past rationales, so it can attribute a change in score to an entry it wrote. The runtime's prompt renderer caps entries at six per kind (memory, prompt note, skill) to avoid prompt bloat. 

In the Wiki variant, we instruct the orchestrator agent to consult two NetHack strategy pages\footnote{https://nethackwiki.com/wiki/Standard\_strategy, \newline https://nethackwiki.com/wiki/Why\_do\_I\_keep\_dying} prior to making changes. After every iteration, we freeze the store and evaluate it, mounted read-only, on a fixed set of five held-out evaluation seeds, disjoint from the training seeds. For the \emph{skills+wiki} run, we reuse a single training seed and use one subagent per iteration.

We report evaluations on five held-out seeds after each round of the train--reflect--evaluate loop for ten iterations. Held-out scores at a single iteration are noisy due to large behavioral shifts iteration-to-iteration, so we report evaluations pooled from each optimization run's last three iterations.

\section{Prime Agent versus Claude Code}
\label{app:harness-swap}

\autoref{tab:harness-swap} compares Prime Agent with Claude Code \citep{anthropic2025claudecode}. Results suggest that Claude Code performs better on metrics, but uses $2.7\times$ the uncached input tokens and nearly $2\times$ the output tokens.

\begin{table}[H]
\centering\small
\begin{tabular}{lrr}
\toprule
Metric ($n=15$ each) & \baseharness & Claude Code $+$ \netcore \\
\midrule
\balmin              & $1.32 \pm 0.30$ & $1.57 \pm 0.31$ \\
\balmax              & $9.96 \pm 2.19$ & $11.05 \pm 2.50$ \\
Max Dlvl             & $8.0 \pm 0.9$   & $8.40 \pm 0.99$ \\
Max XL               & $2.3 \pm 0.4$   & $2.80 \pm 0.39$ \\
Game calls per life  & $113.6$         & $141.4$ \\
Uncached input tokens & $1.28$M        & $3.40$M \\
Cached input tokens  & $57.3$M         & $96.0$M \\
Output tokens        & $0.20$M         & $0.39$M \\
\bottomrule \\
\end{tabular}
\caption{\textbf{Harness Comparison.} Each cell reports mean $\pm$ standard error over $15$ rollouts ($5$ seeds $\times 3$ repetitions).}
\label{tab:harness-swap}
\end{table}

\end{document}